\documentclass[conference]{IEEEtran}

\usepackage[T1]{fontenc} % Times with every compiler (without it XeTeX falls back to Latin Modern)
\usepackage{cite}
\usepackage{amsmath,amssymb}
\usepackage{graphicx}
\usepackage{booktabs}
\usepackage{xcolor}
\usepackage{tikz}
\usetikzlibrary{arrows.meta,decorations.pathreplacing}
\usepackage[hidelinks]{hyperref}

\newcommand{\pifive}{$\pi_{0.5}$}

\begin{document}

\title{Idle-Frame Removal Can Erase Gripper Events:\\A Data-Export Pitfall in Vision-Language-Action Fine-Tuning}

\author{\IEEEauthorblockN{Xinlei Li, Jing Du, and Xian Li}
\IEEEauthorblockA{Department of Electrical and Computer Engineering, Northeastern University, Seattle, WA, USA\\
\{li.xinle, du.jing2, x.li1\}@northeastern.edu}}

\maketitle

\begin{abstract}
Fine-tuning vision-language-action (VLA) policies on teleoperated demonstrations usually starts by removing idle frames, where the arm barely moves. We show that this step can delete what a policy needs to learn when to close or open the gripper. Operators stop the arm \emph{before} a gripper event, so a pause rule cuts the demonstration right at the event, even when, as in our exporter, it protects the second \emph{after} each gripper change. In our stacking and pouring exports, 49\% and 29\% of gripper events began within three rows of a cut or were dropped, against 5.6\% and 3.1\% after re-exporting without pause removal. \pifive{} models fine-tuned on the trimmed exports predicted far fewer of the affected events in open-loop replay (pouring closes 45\% vs.\ 97\%; stacking releases 53\% vs.\ 95\%). In a pilot on a UR12e arm, the trimmed pouring model never lifted the can (0/5; re-exported 5/10), and the trimmed stacking model released the block over the target in 1/5 trials (re-exported 4/5), holding it for 46\,s or more. We give an audit that runs on the exported data before training, and a protected-window rule, not yet tested in training, that keeps 1\,s on each side of each gripper event while still removing 76--90\% of the pause time.
\end{abstract}


% ---------------------------------------------------------------------
\section{Introduction}

Fine-tuning a pretrained VLA policy such as \pifive{}~\cite{pi05,pi0} on a few dozen teleoperated demonstrations~\cite{gello} is now a common way to deploy it on a new robot~\cite{openpi,lerobot}. Before training, the demonstrations are cleaned. A common step removes idle frames, in which arm motion falls below a threshold~\cite{openvla,rl4vla,practice,agenticteacher}. The motivation is sound: long idle stretches can teach a policy to stall~\cite{openvla,idling}.

\begin{figure}[t]
\centering
\begin{tikzpicture}[x=0.8cm,y=1cm,font=\footnotesize]
  % removed span (interior of the stop) and protected span (after the event)
  \fill[red!12] (3.1,-1.55) rectangle (4.15,1.25);
  \fill[green!12] (4.25,-1.55) rectangle (5.45,1.25);
  \node[red!70!black,align=center] at (3.3,1.5) {removed};
  \node[green!40!black,align=center] at (5.2,1.5) {protected 1\,s};
  % axes
  \draw[-{Latex[length=2mm]}] (0,0) -- (8.2,0) node[right] {$t$};
  \draw[-{Latex[length=2mm]}] (0,-1.5) -- (8.2,-1.5) node[right] {$t$};
  \node[left] at (0,0.55) {arm speed};
  \node[left] at (0,-1.05) {gripper};
  % threshold
  \draw[dashed,gray] (0,0.18) -- (8,0.18) node[right,gray] {$\tau$};
  % speed trace
  \draw[thick,blue!70!black] plot[smooth,tension=0.6] coordinates
    {(0.1,0.15) (0.8,0.9) (1.8,1.0) (2.6,0.55) (3.0,0.12) (3.5,0.05) (4.1,0.06) (4.6,0.13) (5.2,0.7) (6.2,0.95) (7.2,0.8) (7.9,0.4)};
  % gripper state
  \draw[thick,orange!80!black] (0.1,-1.4) -- (4.25,-1.4) -- (4.25,-0.75) -- (7.9,-0.75);
  \node[orange!80!black] at (2.0,-1.22) {open};
  \node[orange!80!black] at (6.6,-0.57) {closed};
  \draw[-{Latex[length=1.6mm]}] (5.6,-1.25) node[right,align=left] {close\\event} -- (4.32,-1.05);
  % cut marker
  \draw[very thick,red!70!black] (4.15,-1.6) -- (4.15,1.3);
  \node[red!70!black,align=center,font=\scriptsize] at (4.15,-1.85) {new segment};
  % stop annotation
  \draw[decorate,decoration={brace,amplitude=3pt,mirror}] (3.0,-0.12) -- (4.6,-0.12) node[midway,below=2pt] {stop};
\end{tikzpicture}
\caption{Schematic of the failure. The operator stops above the object and then closes the gripper. The pause rule removes the interior of the stop and starts a new segment there, so the close sits at the cut; its safeguard protects 1\,s \emph{after} the gripper change, not the stop \emph{before} it.}
\label{fig:schematic}
\end{figure}
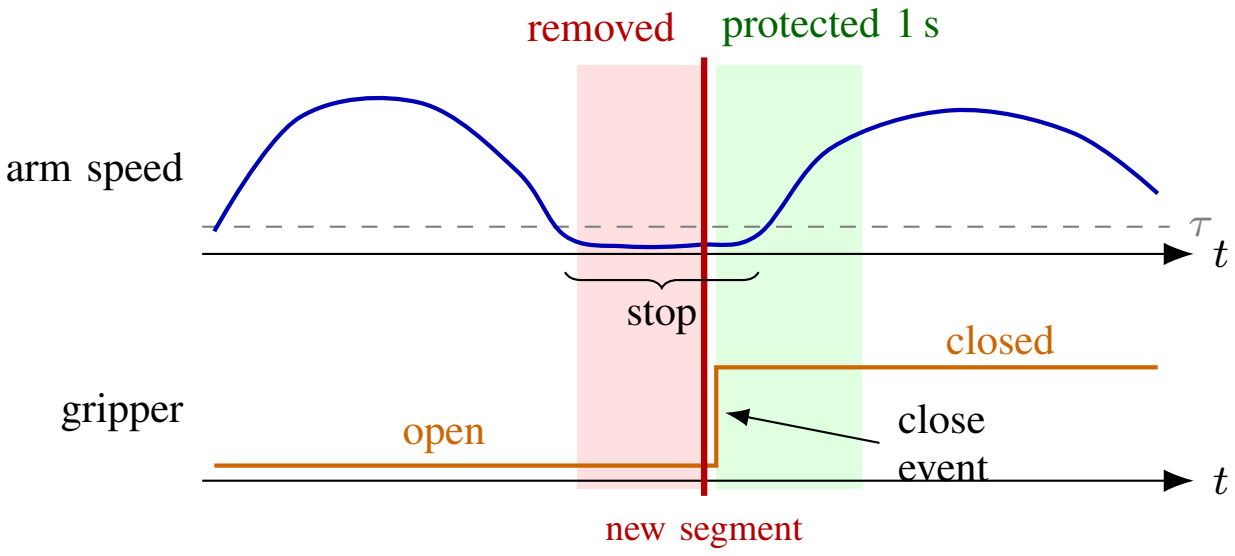

The threshold looks at arm motion, but closing and opening the gripper are discrete events that often happen while the arm is still: operators stop above the object, check the alignment, and then close the gripper, and they stop again over the target before they open it. A motion rule removes these stops, so the gripper event ends up at the edge of a cut (Fig.~\ref{fig:schematic}). A safeguard that protects the frames \emph{after} a gripper change does not help, because the removed stop comes \emph{before} it.

We found this failure while deploying \pifive{} on a UR12e arm. The pouring model reached the can and hovered without closing; the stacking model carried the block to the target and never let go. Re-exporting the same demonstrations without pause removal, and changing nothing else, restored the affected events offline and, in a small pilot, in part on the robot. Our contributions are: (1) an explanation of how a pause rule erases gripper events even with a post-event safeguard, with an audit that detects it from the exported data alone; (2) offline and real-robot evidence on two tasks from models that differ only in the export, where the event type that the audit flags most is the one each trimmed model fails on most; and (3) a protected-window export rule and a checklist that cost no training compute. The study covers one robot, one policy family, and two tasks; we report a measured pitfall with a simple check, not a benchmark.

% ---------------------------------------------------------------------
\section{Related Work}

\textbf{Idle and no-op filtering.} OpenVLA found many all-zero actions in BridgeData~V2 and filtered them before training~\cite{openvla}. Liu et al.\ discard actions with small position and rotation changes because idle data made a fine-tuned OpenVLA get stuck~\cite{rl4vla}. A recent \pifive{} pipeline drops stationary frames with a joint-change threshold and debounces the gripper signal~\cite{practice}. Agentic-Teacher removes idle frames but keeps every frame in which the gripper command changes~\cite{agenticteacher}. These rules judge a frame by its own change; none that we found protects the stop \emph{before} a gripper change.

\textbf{Idling and critical frames.} Chen et al.\ observe that policy idling can come from small actions near grasping and insertion, and that filtering pauses can hurt performance in other ways~\cite{idling}. FrameSkip trains on the most informative frames and can explicitly keep gripper-transition frames~\cite{frameskip}. Liu et al.\ test upweighting the frames near gripper changes and contact~\cite{perfectdemo}. Our work is complementary: we show that a pause rule with a gripper safeguard can still erase gripper events when the safeguard points the wrong way in time, and measure the effect on a real arm.

% figure* floats to the top of the page AFTER the one where it is defined, so it is defined here,
% two sections before the results it illustrates, to keep it off the reference page.
\begin{figure*}[t]
\centering
\includegraphics[width=0.82\textwidth]{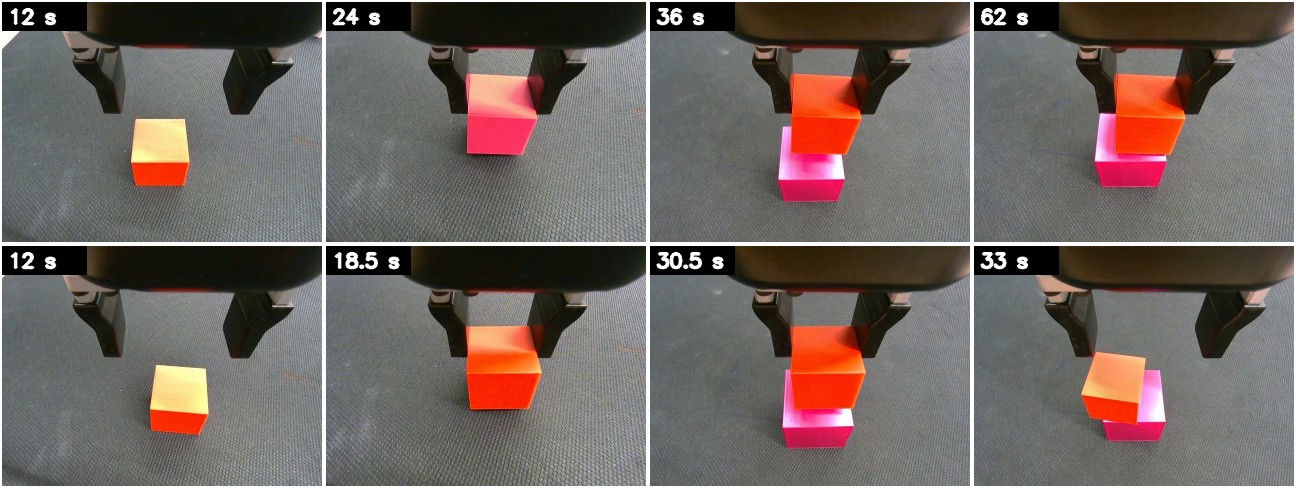}
\caption{Wrist-camera frames from the same stacking start (seconds since the policy started). Top, trimmed export: closes at 23.0\,s, reaches the cube at 31.5\,s, still holds the block at 62\,s, and never opens before the 90\,s limit. Bottom, re-exported data: closes at 17.4\,s, reaches the cube at 27.1\,s, and opens at 32.1\,s.}
\label{fig:rollouts}
\end{figure*}

% ---------------------------------------------------------------------
\section{Setup}

\textbf{Hardware.} A UR12e arm with a Robotiq Hand-E gripper (stock fingers for stacking, 3D-printed can fingers for pouring), a wrist RealSense D405 and two third-person D435IF cameras ($640\times480$, 30\,fps). Demonstrations were teleoperated with a GELLO leader arm~\cite{gello}. The policy ran on an RTX 2000 Ada (16\,GB) in the robot PC, with a median latency of about 300\,ms.

\textbf{Tasks.} \emph{Stacking}: place a red or white block, named in the prompt, on a purple cube; 70 demonstrations; success if the block rests on the cube 3\,s after release. \emph{Pouring}: pour from a soda can into a 3D-printed cup and set the can back upright; 60 demonstrations; success if the can is tilted over the cup and returned upright, with the cup upright.

\textbf{Export.} The lab's exporter writes LeRobot v3.0 datasets~\cite{lerobot}. It samples a row every 5\,mm of flange motion or 10 raw units of gripper change (of 255), and at least every 200\,ms; a camera dropout starts a new segment, and segments under 16 rows are dropped. The original export also removes pauses: spans of at least 0.5\,s in which the flange stays within a 2\,mm box, rotates less than $0.5^\circ$, and the gripper changes by at most 2 units. It removes the interior of each pause, keeping 0.1\,s at each end, and splits the demonstration there. As a safeguard, a gripper change of at least 10 units protects the following 1\,s. The re-export turns pause removal off and is otherwise identical (stacking 208 vs.\ 135 segments, 18{,}572 vs.\ 20{,}071 rows; pouring 296 vs.\ 197, 31{,}405 vs.\ 33{,}053).

\textbf{Training.} All four models fully fine-tune \pifive{} base with openpi~\cite{openpi} for 5{,}000 steps (batch 16, AdamW, peak learning rate $2.5\times10^{-5}$ with cosine decay); their profiles differ only in the dataset. Actions are absolute joint positions and the gripper, predicted in chunks of $H=50$~\cite{act} and executed with real-time chunking~\cite{rtc}, re-querying every 8 actions. The action rate is 5\,Hz (stacking) or 3.5\,Hz (pouring) near the table and rises to 15\,Hz higher up.

\textbf{Offline metric.} For each task, we replay 20 re-exported segments that contain gripper events and query both models every 5 rows. An event is a change of the recorded gripper by more than 40 units within 10 rows; a query in the 30 rows before it predicts the event if its chunk moves the gripper more than 40 units in that direction. The segments are training data, not a held-out split, so the replay diagnoses what each model learned from its export, not generalization. The queries before one event are correlated, so we report counts without tests. Four stacking predictions were written down and hashed before the replay ran.\footnote{Predictions for the trimmed vs.\ the re-exported stacking model: (P1) closes predicted at least 15 points less often; (P2) releases predicted at least 15 points less often; (P3) a release deficit at least as large as the close deficit; (P4) more queries predicted to stand still. All four held (P4: 2.9\% vs.\ 0.5\%). SHA-256 of the prediction file: \texttt{1f4c65f2\allowbreak e80b3549\allowbreak b4dfbcdb\allowbreak adbba418\allowbreak 193347ba\allowbreak 7b58033f\allowbreak 9cef2ffc\allowbreak 53b0daeb}; the file is in the repository linked in Section~\ref{sec:diagnosis}.}

\textbf{Robot protocol.} Start positions are recorded demonstration starts in densely demonstrated areas. Both models run at the same positions with the same configuration, all grasp and release assists off, and time limits of 150\,s (pouring) and 90\,s (stacking). We score \emph{close} (object lifted $\geq$2\,cm for 1\,s); \emph{release} (pouring: the gripper opens only after the can is set down; stacking: the block is released over the cube, the primary stacking metric, declared before any trial of the trimmed model); and task success. A policy-caused operator stop is a failure; attempts with a wrong start, a broken finger, or operator contact are to be repeated. We did not do this for the pouring trials with operator contact, which we found on video review (Section~\ref{sec:results}). We report Wilson 95\% intervals and two-sided Fisher exact tests.

% ---------------------------------------------------------------------
\section{Diagnosis}
\label{sec:diagnosis}

The audit finds gripper events in the re-export, which keeps all of them (for the other datasets in Table~\ref{tab:audit}, in the export itself). The gripper counts as closed above 50 and open below 40 raw units, and each change of state is an event $g$. Its time is the \emph{onset}: the first row of the continuous gripper movement (more than 1 unit per row) that leads to the change, since this is where the policy must learn to start the gripper. Let $G$ be the set of events and $C$ the points at which an export starts a new segment. For each $g \in G$, let $d(g)$ be the number of exported rows between the onset row of $g$ and the nearest $c \in C$. An event is \emph{dropped}, with $d(g)=0$, if its onset is not in the export, because it fell in a removed pause or in a segment discarded for its length. The audit reports
\begin{equation}
A_k = \frac{1}{|G|} \sum_{g \in G} \mathbf{1}\left[ d(g) \le k \right],
\end{equation}
the share of gripper events within $k$ rows of a cut. It needs only the exported data and logs; a script that computes it is at \url{https://github.com/Xinleilijonathan/gripper-cut-audit}, with our export logs, replay outputs, and trial records (archived, DOI \href{https://doi.org/10.5281/zenodo.25741729}{\nolinkurl{10.5281/zenodo.25741729}}).

\begin{table}[t]
\centering
\caption{Export audit, $k=3$ rows. Trim: original export with pause removal; none: re-export without it.}
\label{tab:audit}
\setlength{\tabcolsep}{3pt}
\begin{tabular}{lcccc}
\toprule
Dataset & Demos & Events & $A_3$ trim & $A_3$ none \\
\midrule
Stacking & 70 & 143 & 70 (49\%) & 8 (5.6\%) \\
\quad closes & & 73 & 29 (40\%) & 4 (5\%) \\
\quad releases & & 70 & 41 (59\%) & 4 (6\%) \\
Pouring & 60 & 127 & 37 (29\%) & 4 (3.1\%) \\
\quad closes & & 64 & 31 (48\%) & 3 (5\%) \\
\quad releases & & 63 & 6 (10\%) & 1 (2\%) \\
\midrule
\multicolumn{5}{l}{\emph{Other lab datasets$^\S$}} \\
Pick-and-place, white & 60 & 96 & 18 (19\%) & -- \\
Pick-and-place, red & 60 & 115 & 23 (20\%) & -- \\
Pick-and-place, white (new) & 54 & 96 & 20 (21\%) & -- \\
Push cube$^\dagger$ & 80 & 80 & 4 (5\%) & -- \\
Drawer$^\ddagger$ & 66 & 232 & -- & 9 (3.9\%) \\
\bottomrule
\end{tabular}
\\[2pt]
\footnotesize $^\S$From each export alone. The rates of the trimmed ones are likely underestimates: an event that was cut out entirely cannot be found this way (stacking would read 46\%, not 49\%; pouring, which lost no whole event, 30\%, not 29\%). $^\dagger$Only event: a close at the start. $^\ddagger$No pause removal (baseline).
\end{table}

Pause removal put 49\% of stacking and 29\% of pouring events within three rows of a cut, against 5.6\% and 3.1\% in the re-exports (Table~\ref{tab:audit}; exact McNemar test on the paired events, $p\approx4\times10^{-19}$ and $2\times10^{-10}$).\footnote{An earlier version of the audit with a different event definition gave 43\% (trimmed) and 4.9\% (re-exported) for stacking. The stacking replay predictions were made from those numbers before the replay ran. Releases were hit harder than closes under both definitions (54\% vs.\ 33\% earlier, 59\% vs.\ 40\% now).} The other trimmed lab datasets are affected too (19--21\%), except cube pushing, whose only gripper event is at the start; an untrimmed one (drawer) sits at 3.9\%. The damage depends on the event type. In pouring, closes were hit (48\%) and releases hardly (10\%). In stacking, releases were hit hardest (59\%): the onset of 19 of the 70 was dropped, 8 in a removed pause and 11 in a discarded short segment left by a pause split, and for 16 of them no part of the opening movement was exported. The first close began within three rows after a cut, or was dropped, in 31 of 60 pouring and 27 of 70 stacking demonstrations (re-export: 2 and 3). The safeguard did not help, because the removed stop precedes the gripper change.

% ---------------------------------------------------------------------
\section{Results}
\label{sec:results}

\begin{table}[t]
\centering
\caption{Trimmed vs.\ re-exported models. Offline rows count replay queries; real-robot rows count trials.}
\label{tab:results}
\setlength{\tabcolsep}{3.5pt}
\begin{tabular}{lccc}
\toprule
 & Trimmed & Re-exported & $p$ \\
\midrule
\multicolumn{4}{l}{\emph{Offline replay, pouring}} \\
Close predicted & 32/71 (45\%) & 69/71 (97\%) & -- \\
Release predicted & 52/57 (91\%) & 50/57 (88\%) & -- \\
\multicolumn{4}{l}{\emph{Offline replay, stacking}} \\
Close predicted & 58/86 (67\%) & 84/86 (98\%) & -- \\
Release predicted & 49/93 (53\%) & 88/93 (95\%) & -- \\
\midrule
\multicolumn{4}{l}{\emph{Real robot, pouring}} \\
Close (can lifted) & 0/5 & 5/10 & 0.101 \\
Release$^\dagger$ & 0/5 & 0/10 & 1.000 \\
Task success$^\dagger$ & 0/5 & 0/10 & 1.000 \\
\midrule
\multicolumn{4}{l}{\emph{Real robot, stacking}} \\
Close (block lifted) & 3/5 & 4/5 & 1.000 \\
Release over target$^*$ & 1/5 & 4/5 & 0.206 \\
Task success & 0/5 & 4/5 & 0.048 \\
\bottomrule
\end{tabular}
\\[2pt]
\footnotesize $^*$Primary stacking metric, declared before any trial of the trimmed model. $^\dagger$Without operator contact; three more pours were completed with it (see text). Pouring: trimmed model at 5 of the re-exported model's 10 positions; at those 5, the re-exported model scored 3/5, 0/5, and 0/5. Stacking: the same 5 positions for both.
\end{table}

\textbf{Offline.} In each task, the larger deficit falls on the event type that the audit flags most (Table~\ref{tab:results}). In pouring, the trimmed model predicted 45\% of closes against 97\%, and releases were unaffected (91\% vs.\ 88\%), matching audit rates of 48\% and 10\%. In stacking, the release deficit (53\% vs.\ 95\%) exceeded the close deficit (67\% vs.\ 98\%), as the higher release audit rate predicted. The replay includes the stops that the trimmed model never saw in training; this favours the re-exported model, but these are also the states it meets on the robot.

\textbf{Real robot, pouring.} The trimmed model never lifted the can (0/5, Wilson 0--0.43): in four trials it never commanded a close, hovering or descending onto the can with open fingers, and in one it closed in the air. The re-exported model lifted the can in 5/10 (0.24--0.76; $p=0.101$) but completed no pour on its own (0/10, 0--0.28). On video review after the trials, we found the operator's hand at the can or cup in all five trials with a lift, 15--88\,s after it. Three of these pours were completed (in one of them, contact is likely but not certain), one timed out, and in one the cup had already been knocked over. By our protocol such attempts should have been repeated. We count the lifts, which all came before any contact, but no release or success; leaving out the four trials whose outcome the contact could have changed, the model lifted the can in 1/6. It did not stop hovering altogether: four of its five trials without a close hovered, and one was stopped before contact. The plan, fixed before any trial, was to run the trimmed model at only 5 of the 10 positions; at those same 5, the re-exported model lifted the can in 3/5. A short pre-declared extra round with a reprinted finger was stopped after three of four planned trials because the other gripper finger broke and, once taped, changed the wrist-camera view (task success: trimmed 0/1, re-exported 1/2, a pour without contact); it is not pooled with Table~\ref{tab:results}.

\textbf{Real robot, stacking.} Here the failure was the release (Fig.~\ref{fig:rollouts}). The trimmed model carried the block over the cube in 3/5 trials but released it there once (0.04--0.62), 46\,s after arriving; twice it was still holding at the 90\,s limit, 58 and 66\,s after arriving. The re-exported model released over the cube in 4/5 trials (0.38--0.96), 4.1--8.3\,s after arriving, and all four blocks stayed on (success 0/5 vs.\ 4/5, $p=0.048$). The release comparison is not significant ($p=0.206$), and no $p$-value would survive a correction for the six tests. In an earlier scene with the cube 2\,cm from its demonstrated position, run only with the re-exported model, it released over the cube in 5/7 trials, but only one block stayed on.

% ---------------------------------------------------------------------
\section{A Protected-Window Export Rule}

We tested the simplest fix on the robot: disabling pause removal. A cheaper alternative keeps most of it: never remove frames within $[g - w_{\text{pre}},\, g + w_{\text{post}}]$ of any gripper event $g$. We simulated $w_{\text{pre}} = w_{\text{post}} = 1$\,s on the re-exported rows: we removed the original pause spans outside the windows, kept the camera cuts, and exempted segments that overlap a window from the 16-row minimum. The rule still removes 76\% (stacking) and 90\% (pouring) of the pause time, and $A_3$ falls to 5.6\% and 3.1\%, the same as without pause removal; each remaining event sits next to a camera dropout. The exemption matters: without it, nine events, seven of them stacking releases, are dropped with the 5--15-row segments around them, and $A_3$ is 9.8\% and 3.9\%. We did not train with this rule. Keeping only the transition frame~\cite{frameskip,agenticteacher} keeps the label but may still drop the stop before it.

\textbf{Checklist before training.} (1) Compute $A_k$ separately for closes and releases of every exported dataset. (2) Plot the gripper channel against the cut positions for three random demonstrations. (3) Replay close and release prediction on a few segments before using robot time. (4) Store the export settings with the dataset.

% ---------------------------------------------------------------------
\section{Limitations and Conclusion}

The study uses one arm, one policy family, two tasks, and one trimming rule, which also splits the demonstration at each pause and discards short segments. An exporter that drops idle frames without splitting would discard no short segments but would leave time jumps inside the action chunks; we did not test this case. The robot comparison is a pilot with 5--10 trials per model, and only a secondary metric reaches $p<0.05$. The replay uses training data and is a proxy for closed-loop behaviour. The models ran in blocks rather than interleaved; the re-exported pouring block was slightly brighter than the demonstrations, and a pouring finger was glued during it. Scoring was not blinded. The operator's hand was at the can or cup after every lift of the re-exported pouring model, so these trials support a claim about closing only. We did not train with the protected-window rule.

Idle-frame removal is a reasonable default, but a rule that looks only at arm motion can erase the moments when the gripper acts, and a safeguard placed after the gripper change does not stop it. A short audit of the exported data, split by event type, flags the problem before training.

\section*{Acknowledgment}
We thank Wenyuan (Sal) Sheng for writing the original data-collection and inference software, for the wrist camera, and for ideas on the experimental design, and Northeastern University Research Computing for access to the Explorer cluster, on which all models were trained.

\bibliographystyle{IEEEtran}
\bibliography{refs}

\end{document}